\documentclass[sigconf, nonacm]{acmart}
\newcommand{\method}{Vista}

\author{Yichun Wang}
\affiliation{%
  \institution{Tsinghua University}
  \city{Beijing}
  \country{China}
}
\email{wyc22@mails.tsinghua.edu.cn}

\author{Minghua Ma}
\affiliation{%
  \institution{Microsoft}
  \city{Redmond}
  \country{USA}
}
\email{minghuama@microsoft.com}

\author{Hang Dong}
\affiliation{%
  \institution{Microsoft}
  \city{Beijing}
  \country{China}
}
\email{hangdong@microsoft.com}

\author{Qingwei Lin}
\affiliation{%
  \institution{Microsoft}
  \city{Beijing}
  \country{China}
}
\email{qlin@microsoft.com}

\author{Yingnong Dang}
\affiliation{%
  \institution{Microsoft}
  \city{Redmond}
  \country{USA}
}
\email{yidang@microsoft.com}

\author{Dongmei Zhang}
\affiliation{%
  \institution{Microsoft}
  \city{Beijing}
  \country{China}
}
\email{dongmeiz@microsoft.com}

\author{Saravan Rajmohan}
\affiliation{%
  \institution{Microsoft}
  \city{Redmond}
  \country{USA}
}
\email{saravar@microsoft.com}

\author{Kaibo Wang}
\affiliation{%
  \institution{Tsinghua University}
  \city{Beijing}
  \country{China}
}
\email{kbwang@tsinghua.edu.cn}

\author{Qi Zhang}
\affiliation{%
  \institution{Microsoft}
  \city{Beijing}
  \country{China}
}
\email{qi-zh@outlook.com}

\usepackage{booktabs}
\usepackage{adjustbox}
\graphicspath{{figures/}}

\begin{document}

\title{\method{}: A Detect-then-Verify Framework for Zero-Shot Multivariate Time Series Anomaly Detection}

\begin{abstract}
Multivariate time series are central to cloud monitoring and industrial telemetry, where anomalies signal service degradation or equipment faults while target-domain labels remain scarce at deployment. Label-free statistical detectors scan long streams quickly, yet their raw anomaly scores cannot be calibrated reliably across unknown fault types and leave event boundaries and affected channels unresolved. Recent LLM detectors offer a zero-shot alternative, yet prompting over long, mostly normal streams forces global search for rare events; scanning channels independently also misses correlation breaks and causes LLM calls to scale with channel count. We present \method{} (\textbf{V}erifiable \textbf{I}nspection of \textbf{S}tatistical \textbf{T}ime-Series \textbf{A}nomalies), a training-free detect-then-verify framework that separates high-recall statistical screening from LLM verification grounded in local and cross-channel evidence. Stage~1 runs a fixed statistical detector bank to propose structured anomaly claims and merges related triggers by type and channel set. Stage~2 verifies compatible claim batches using bounded local context and cross-channel summaries compared against the rest of the stream, rejecting false alarms while refining accepted event boundaries and supporting channels. We introduce a diagnostic SNR analysis that separates Stage~1 background filtering from Stage~2 verification gain. Across synthetic and real monitoring streams, \method{} consistently outperforms zero-shot LLM and VLM detectors in event localization and cross-channel fault detection, ranks first in both mean and median accuracy across all evaluated streams against individual and fused label-free statistical baselines, cuts billed API cost on real monitoring streams by 80.2\%, and reduces end-to-end wall-clock latency on long streams.
\end{abstract}


\maketitle
\pagestyle{plain}

\section{Introduction}
\label{sec:intro}

Multivariate time series are generated continuously across cloud services and industrial systems, where anomalies signal service degradation, equipment faults, or unsafe operating states~\cite{ren2019sr,su2019omnianomaly,audibert2020usad,li2021interfusion,feng2021nsibf,han2022fusagnet,yang2023dcdetector}. Effective monitoring in these streams requires both accurate temporal localization and reasoning over dependencies among channels.

Most learning-based detectors fit a model or calibrate thresholds on target-domain data. At deployment stage, however, confirmed failures are scarce and normal operating behavior is still evolving, leaving no target labels for supervised tuning. Classical label-free detectors remain attractive because they scan streams quickly without training, yet each detector relies on narrow statistical assumptions. A method that performs well on isolated point outliers or univariate shifts can collapse on correlation breaks or noisy telemetry, and operators cannot know ahead of time which fault types will occur in a new stream. Statistical detectors also emit only raw anomaly scores without semantic meaning and with overlapping triggers, leaving event boundaries, supporting channels, and operational context unresolved.

Large language models complement statistical scanning by interpreting domain semantics and cross-channel structure around candidate events~\cite{alnegheimish2024sigllm,liu2024llmad,zhou2025can,llmtsad2025,tsagent2025}. Direct prompting, however, assigns the LLM an ill-suited global search task over long, mostly normal sequences where brief events are diluted by background observations. Moreover, existing zero-shot LLM and VLM detectors such as AnomLLM, LLM-TSAD, and SigLLM target univariate series; applying them to multivariate streams requires scanning each channel independently and taking the union of per-channel detections. Scanning channels separately blinds the model to cross-channel interactions, scales LLM calls linearly with both channel count and stream length, and incurs heavy token overhead and JSON parsing failures on long multi-channel streams.

\begin{figure*}[!t]
  \centering
  \includegraphics[width=0.83\textwidth]{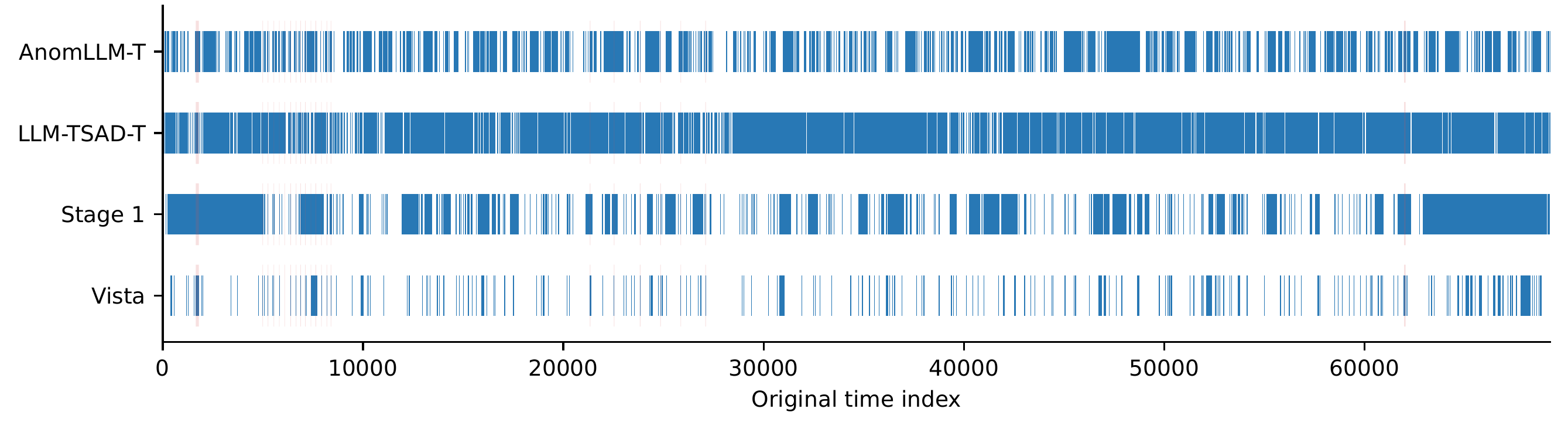}
  \Description{Ground truth and DeepSeek-Flash predictions across the GECCO sequence.}
  \caption{Text-mode predictions on GECCO using DeepSeek-Flash. Red bands mark ground-truth anomalies; blue bars mark predicted timestamps.}
  \label{fig:motivation}
\end{figure*}

Figure~\ref{fig:motivation} compares text-mode predictions on GECCO~\cite{moritz2018gecco}. Under DeepSeek-Flash text mode, AnomLLM-T and LLM-TSAD-T alert on nearly half to over two-thirds of the entire stream, and Stage~1 proposes broad candidate regions covering almost half the timeline. \method{} narrows predicted timestamps down to 10.5\% while retaining a timestamp recall of 0.926. Broad statistical scanning should therefore maximize recall at low CPU cost, while LLM reasoning should run strictly on bounded, event-level evidence.

To combine both strengths, we introduce \method{}, which connects full-stream statistical screening on CPU with localized LLM verification through a \emph{structured anomaly claim} specifying a candidate interval, candidate channels, and an initial anomaly type. Across synthetic and real monitoring streams, this division yields strong event localization, especially on correlation breaks where per-channel scanning fails, while cutting total API cost on real monitoring streams by 80.2\% and lowering end-to-end latency by up to 63.3\% on long streams.

Our contributions are summarized below:
\begin{itemize}
    \item We propose \method{}, a training-free two-stage framework that connects statistical screening and LLM verification through a structured event claim. By merging overlapping triggers and batching compatible claims for verification, \method{} replaces per-channel sliding-window scans with focused event inspection, achieving higher accuracy, lower API cost, and lower end-to-end latency on long streams.
    \item We equip LLM verification with multivariate analytical tools that address both anomaly judgment and localization. Cross-channel summaries compared against the rest of the stream help the LLM catch subtle correlation breaks and reject false alarms, while indexed local windows allow it to tighten event boundaries and pinpoint the supporting channels.
    \item We introduce a diagnostic SNR factorization at the timestamp level that separates how much normal background Stage~1 filters out from how much Stage~2 further improves precision. Combined with empirical evaluation across varying stream lengths, dimensionalities, and LLM backbones, this analysis quantifies each stage's gain and shows that Stage~2 still improves SNR and reduces requests even when Stage~1 coverage saturates on dense streams.
\end{itemize}

\section{Preliminaries}
\label{sec:prelim}

\noindent\textbf{Zero-Shot Detection.}
\label{sec:prelim:formulation}
Let $X=(\mathbf{x}_0,\ldots,\mathbf{x}_{N-1})\in\mathbb{R}^{N\times D}$ denote a target-domain stream with $N$ time steps and $D$ channels, indexed by $[D]=\{0,\ldots,D-1\}$. Its ground-truth label sequence is $y\in\{0,1\}^N$, where $y_t=1$ marks an anomaly at time $t$ and $y_t=0$ marks normal operation. The detector observes $X$ together with any publicly available channel descriptions, receives no labeled target-domain examples, and performs no target-specific training or threshold tuning. We operate in the offline detection setting, where the complete sequence $X$ is available for preprocessing and estimating background statistics.

The detector outputs $\hat{y}\in\{0,1\}^N$, where contiguous positive timestamps define predicted events, each optionally accompanied by a nonempty set of supporting channels and natural-language reasoning.

\noindent\textbf{Candidate Events and Structured Claims.}
\label{sec:prelim:claim}
Let $\mathcal{I}$ contain half-open intervals $I=[s,e)$ with $0\leq s<e\leq N$, and let $\mathcal{A}$ denote the set of Stage~1 anomaly types. A candidate event hypothesis is
\[
 h=(I,S,a)\in\mathcal{H}
 =\mathcal{I}\times\bigl(2^{[D]}\setminus\{\emptyset\}\bigr)\times\mathcal{A},
\]
where $I$ specifies the candidate time interval, $S$ identifies candidate channels, and $a$ records the initial anomaly type. A structured claim pairs this hypothesis with auxiliary statistical evidence:
\[
 c=(h_c,E_c), \qquad h_c=(I_c,S_c,a_c)\in\mathcal{H}.
\]
The set of claims entering verification is $\mathcal{C}$.

\noindent\textbf{Verification Task.}
\label{sec:prelim:protocol}
For each claim $c\in\mathcal{C}$, Stage~2 returns a structured verdict
\[
 v_c=(r_c,\widetilde{I}_c,\widetilde{S}_c,\widetilde{a}_c,\gamma_c).
\]
Here $r_c\in\{\text{accept},\text{reject}\}$ is the binary decision and $\gamma_c\in[0,1]$ is confidence. An accepted claim supplies a refined interval $\widetilde{I}_c$, a supporting channel set $\widetilde{S}_c$, and an optionally revised anomaly label $\widetilde{a}_c$. Rejected claims are discarded, and the refined intervals of accepted claims produce $\hat{y}$.

\section{Method}
\label{sec:method}

\begin{figure*}[!t]
  \centering
  \includegraphics[width=0.92\linewidth]{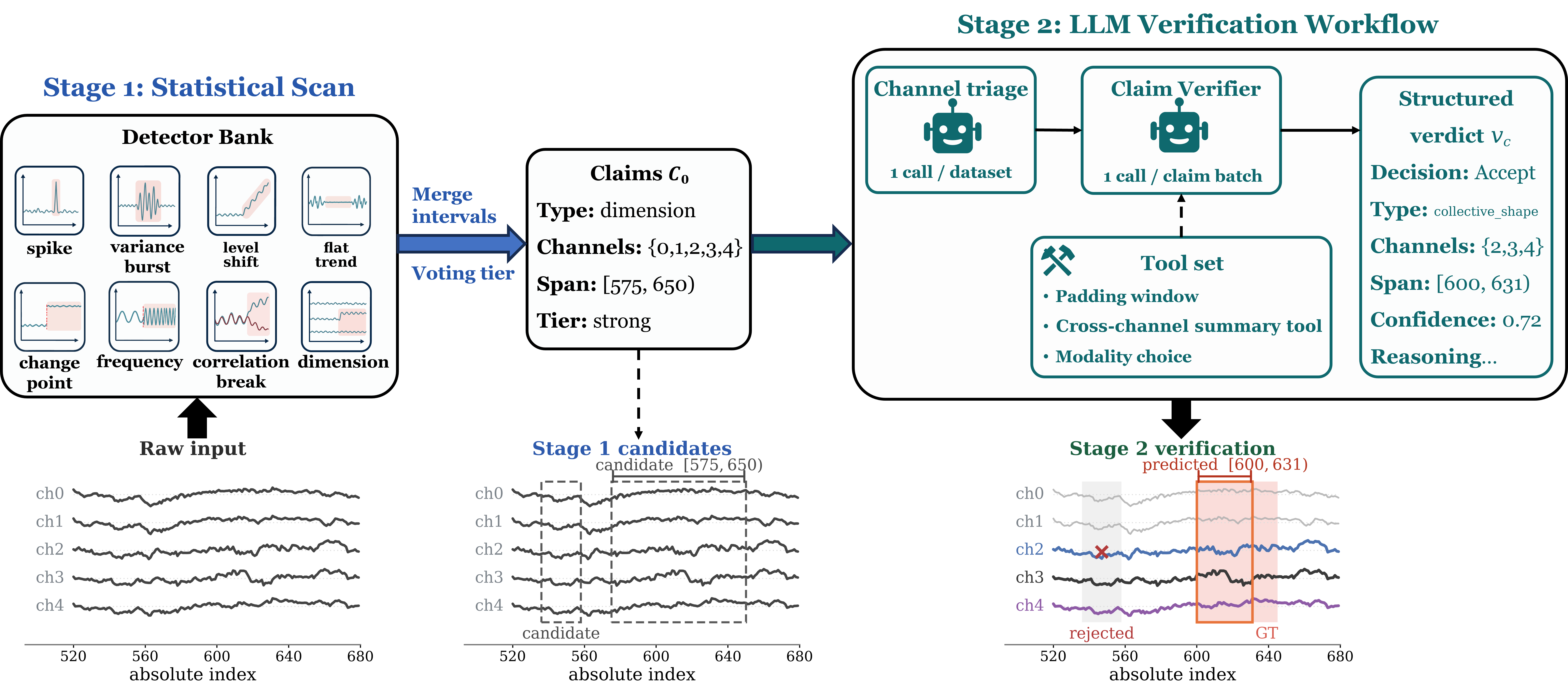}
  \Description{Statistical candidate discovery, structured claims, local verification and aggregation.}
  \caption{Overview of \method{}. Stage~1 scans the full stream on CPU across the eight anomaly types in $\mathcal{A}$ using nine detectors. Claim construction merges related triggers into candidate intervals tagged with anomaly type and candidate channels. Stage~2 verifies compatible claim batches against local windows and cross-channel summaries and returns structured verdicts $v_c$.}
  \label{fig:pipeline}
\end{figure*}

Figure~\ref{fig:pipeline} illustrates the \method{} pipeline. The subsections below detail Stage~1 screening, structured claim construction, Stage~2 claim verification, and compatible batching with timeline aggregation.

\subsection{Stage 1 Statistical Screening}
\label{sec:method:stage1}
Since Stage~2 only inspects proposed regions, Stage~1 aims for broad fault coverage without target-domain tuning. \method{} scans $X$ with nine label-free detectors. Seven univariate tests cover six within-channel anomaly families, including point spikes via raw-value and STL-residual checks, level shifts, variance bursts, persistent change points, flat trends, and dominant-frequency shifts. Two multivariate tests monitor cross-channel structure through windowed pairwise correlation breaks and large PCA reconstruction residuals, where dimensionality anomalies flag windows departing from PCA channel relationships fitted on the full stream. Because Stage~2 filters out false alarms, Stage~1 uses fixed, recall-oriented cutoffs across all datasets and tags each trigger with an initial label from $\mathcal{A}$, a severity score, and its detector source.

High recall must still remain computationally bounded on long or noisy streams. Stage~1 estimates background statistics such as robust location, scale, and PCA subspace projections directly from $X$, while adapting window lengths to stream duration and keeping cutoffs fixed across all datasets. To prevent noisy channels or wide telemetry from overwhelming verification, Stage~1 caps the number of candidate intervals per channel and restricts pairwise correlation scanning to moderate channel counts, keeping CPU cost and candidate volume predictable. All shared detector rules and constants appear in Appendix~\ref{app:detectors}. Because Stage~1 communicates solely through typed hypotheses $h=(I,S,a)\in\mathcal{H}$, new domain-specific statistical tests can be added without modifying claim construction or Stage~2.

\subsection{Structured Claim Construction}
\label{sec:method:claims}
A single physical fault routinely fires multiple Stage~1 detectors across adjacent windows, so verifying every raw trigger wastes API calls, whereas merging all overlapping triggers regardless of type or channels collapses concurrent faults from different channels or types into ambiguous intervals. \method{} instead buckets proposals by exact anomaly type and exact channel set, then merges nearby intervals within each bucket using the adaptive gap rule in Appendix~\ref{app:aggregation}, keeping distinct event hypotheses separated.

Each merged bucket forms one structured claim $c=(h_c,E_c)$ with $h_c=(I_c,S_c,a_c)$. The merged span $I_c$ defines the candidate window, while $E_c$ preserves peak severity, contributing detector types, and a voting tier counting how many distinct detector types overlap the region. Passing this voting tier to Stage~2 lets the verifier scrutinize single-detector triggers more strictly than regions flagged by multiple detectors. Downstream components read the same claim tuple directly, where $I_c$ separates the candidate interval from the rest of the stream, $S_c$ selects the candidate channels to evaluate, and $a_c$ routes cross-channel summary tools and controls batching. Merging yields the candidate claim set $\mathcal{C}_0$ passed into Stage~2.

\subsection{Stage 2 Claim Verification}
\label{sec:method:stage2}
Stage~2 verifies each claim with lightweight analytical tools conditioned on $h_c$. When a dataset supplies physical channel descriptions, a one-time channel triage call partitions channels into core process variables and operational channels that act as confounders. Claims triggered exclusively by confounders are dropped and surviving claims are projected onto core variables, filtering $\mathcal{C}_0$ into the retained claim set $\mathcal{C}$ while keeping all channel descriptions as context. When only generic channel identifiers exist, triage is skipped automatically and $\mathcal{C}=\mathcal{C}_0$.

For each retained claim, \method{} extracts a local window around $I_c$ whose padding scales with the claim length, clipped to $[0,N)$ following Appendix~\ref{app:aggregation}. Surrounding observations show whether a spike or step quickly reverts to baseline, and absolute stream indices anchor refined boundaries directly to $X$. To keep prompts compact on wide streams, indexed numerical samples include up to the first five candidate channels, whereas for multivariate claims \method{} computes cross-channel summaries over the entire candidate channel set $S_c$ compared against the rest of the stream, contrasting pairwise correlations inside $I_c$ against outside timestamps and testing whether any channel departs from linear relationships fitted on the rest of the stream. Because correlation breaks often leave single-channel levels and scales nearly unchanged, these summaries expose cross-channel breaks inside a compact prompt.

Stage~2 then returns a complete verdict $v_c=(r_c,\widetilde{I}_c,\widetilde{S}_c,\widetilde{a}_c,\gamma_c)$ in one pass. Accepted claims receive tightened boundaries $\widetilde{I}_c$ clipped to the padded window, decisive supporting channels $\widetilde{S}_c$, confidence $\gamma_c$, concise reasoning, and an optionally revised label $\widetilde{a}_c$ that refines coarse Stage~1 tags into more descriptive physical labels. Text mode supplies indexed numerical samples while vision mode appends a rendered plot of the same padded window, sharing identical claim schemas, prompt rules, and automated JSON parsing as detailed in Appendix~\ref{app:execution}.

\subsection{Compatible Claim Batching and Aggregation}
\label{sec:method:agg}
Verifying every retained claim in a separate LLM call repeats shared prompt instructions and forces the model to judge each claim alone, yet grouping unrelated anomaly types or channel sets together mixes incompatible rules inside one prompt. \method{} batches up to four claims sharing the exact same anomaly type and channel set into a single request with explicit identifiers and independent verdicts. Grouping claims of the same type and channels shares the prompt instructions to reduce request volume and cost, while placing comparable candidates side by side so the verifier can contrast true anomalies against recurring normal fluctuations. Smaller buckets use single-claim verification, and any batch returning malformed JSON or mismatched identifiers falls back to individual re-verification so batching does not compromise reliability.

Finally, accepted verdicts are projected back onto the timeline to form $\hat{y}$. Each accepted claim writes its confidence $\gamma_c$ over $\widetilde{I}_c$, keeping the maximum confidence across overlapping intervals. A short smoothing pass bridges narrow gaps between nearby accepted regions, and a fixed global threshold converts scores into $\hat{y}$ across all datasets as detailed in Appendix~\ref{app:aggregation}.

\section{Signal-Enrichment Analysis}
\label{sec:analysis}
Because accepted claim intervals map directly onto the pointwise output $\hat{y}$, we analyze how Stage~1 background filtering and Stage~2 verification gain combine at the timestamp level. Let $\mathcal{T}=\{0,\ldots,N-1\}$ be the timestamp index set, partitioned into anomalous timestamps $\mathcal{T}_1=\{t:y_t=1\}$ of size $N_1$ and normal timestamps $\mathcal{T}_0=\{t:y_t=0\}$ of size $N_0$. Probabilities below denote empirical fractions under uniform sampling over $\mathcal{T}$. The input anomaly-to-normal ratio is $\mathrm{SNR}_{\mathcal{T}}=N_1/N_0$.

Let $G_t\in\{0,1\}$ indicate whether timestamp $t$ lies inside any Stage~1 proposal, defining the retained timestamps $\mathcal{R}=\{t:G_t=1\}$. Stage~1's empirical true-positive and false-positive coverage rates are
\[
 r=P(G_t=1\mid y_t=1), \qquad f=P(G_t=1\mid y_t=0),
\]
with retained counts $|\mathcal{R}\cap\mathcal{T}_1|=rN_1$ and $|\mathcal{R}\cap\mathcal{T}_0|=fN_0$.

\paragraph{Background Filtering and Verification Difficulty.}
When $f<1$, Stage~1 discards a fraction $1-f$ of normal timestamps from the proposed timestamps, leaving $|\mathcal{R}|=rN_1+fN_0$ retained timestamps with anomaly-to-normal ratio
\[
 \mathrm{SNR}_{\mathcal{R}}
 =\frac{|\mathcal{R}\cap\mathcal{T}_1|}{|\mathcal{R}\cap\mathcal{T}_0|}
 =\frac{r}{f}\,\mathrm{SNR}_{\mathcal{T}}.
\]
Thus Stage~1 enriches the anomaly signal entering verification whenever $r>f$. For any binary downstream decision rule $Z_t$ evaluated on a timestamp subset $\mathcal{S}\subseteq\mathcal{T}$, let its discrimination factor be
\[
 \Gamma_{\mathcal{S}}
 =\frac{P(Z_t=1\mid y_t=1,t\in\mathcal{S})}
        {P(Z_t=1\mid y_t=0,t\in\mathcal{S})}.
\]
Because the output ratio satisfies $\mathrm{SNR}_{\mathrm{out}}=\Gamma_{\mathcal{S}}\,\mathrm{SNR}_{\mathcal{S}}$, reaching a target ratio $\sigma$ requires $\Gamma_{\mathcal{S}}^{\star}(\sigma)=\sigma/\mathrm{SNR}_{\mathcal{S}}$. Substituting $\mathrm{SNR}_{\mathcal{R}}=(r/f)\,\mathrm{SNR}_{\mathcal{T}}$ yields
\[
 \Gamma_{\mathcal{R}}^{\star}(\sigma)=\frac{f}{r}\,\Gamma_{\mathcal{T}}^{\star}(\sigma),
\]
showing that proposal enrichment makes it easier for the verifier to separate anomalies from normal timestamps by the factor $r/f$.

\paragraph{End-to-End Verification Gain.}
Stage~2 operates on padded local neighborhoods and can tighten or extend accepted intervals relative to $\mathcal{R}$. Letting $r_F=P(\hat{y}_t=1\mid y_t=1)$ and $f_F=P(\hat{y}_t=1\mid y_t=0)$ be the final pointwise rates, and defining the post-proposal multipliers $\alpha=r_F/r$ and $\beta=f_F/f$, the final output ratio factorizes directly as
\[
 \mathrm{SNR}_{\mathrm{final}}
 =\frac{r_FN_1}{f_FN_0}
 =\underbrace{\frac{\alpha}{\beta}}_{\text{post-proposal}}
  \cdot\underbrace{\frac{r}{f}}_{\text{Stage~1}}
  \cdot\mathrm{SNR}_{\mathcal{T}}.
\]
The Stage~1 factor $r/f$ measures how much normal background Stage~1 filters out, while $\alpha/\beta$ captures the combined precision gain from Stage~2 verification, boundary refinement, and aggregation. Boundary extension can produce $\alpha>1$, yet the identity holds exactly on observed rates. Section~\ref{sec:exp:ablation} evaluates both factors across all 11 continuous streams.

\section{Experiments}
\label{sec:exp}
Our experiments answer four core questions:
\begin{itemize}
    \item \textbf{Q1.} Does \method{} outperform zero-shot LLM baselines and remain reliable across unknown fault types where individual statistical detectors fail?
    \item \textbf{Q2.} How do cross-channel summaries, compatible claim batching, boundary refinement, and Stage~1 signal enrichment each contribute to final localization and verdict quality?
    \item \textbf{Q3.} Under matched multi-worker execution, where does detect-then-verify cut API cost and end-to-end wall-clock latency?
    \item \textbf{Q4.} Do \method{}'s gains transfer across multimodal vision prompts, closed frontier models, and different verifier backbones?
\end{itemize}
After describing the setup in Section~\ref{sec:exp:setup}, we answer Q1 in Section~\ref{sec:exp:main}, Q2 in Section~\ref{sec:exp:ablation}, Q3 in Section~\ref{sec:exp:efficiency}, and Q4 in Section~\ref{sec:exp:extension}.

\subsection{Experimental Setup}
\label{sec:exp:setup}

\begin{table}[!t]
\centering
\caption{Benchmark suites evaluated in this study, covering 11 continuous multivariate streams across core benchmarks and TSB-AD-M Eval monitoring domains.}
\label{tab:datasets}
\small
\setlength{\tabcolsep}{3pt}
\begin{adjustbox}{width=\linewidth}
\begin{tabular}{@{}llrrl@{}}
\toprule
Tier / Dataset & Domain & Length $N$ & $D$ & Fault characteristics \\
\midrule
\multicolumn{5}{l}{\textit{Core benchmarks, text and multimodal suites}} \\
SYNTH1 & Synthetic & 2,000 & 5 & 10 univariate spikes and shifts, 9.9\% \\
SYNTH2 & Synthetic & 2,000 & 5 & 4 correlation breaks, 10.0\% \\
GECCO & Water quality & 69,261 & 9 & 22 rare sensor events, 1.1\% \\
\midrule
\multicolumn{5}{l}{\textit{TSB-AD-M Eval monitoring streams, DeepSeek-Flash suite}} \\
CATS 1,2,4,5,6 & Sim.\ control & 100k--350k & 17 & 5 multi-event streams, 2.0\%--4.9\% \\
SMD 8 & Server metrics & 21,203 & 38 & Dense multi-metric alerts, 3.7\% \\
Exathlon 3 & Spark traces & 43,066 & 31 & Distributed workload faults, 12.6\% \\
SWaT 1 & Water testbed & 14,996 & 66 & High-dimensional process faults, 13.2\% \\
\bottomrule
\end{tabular}
\end{adjustbox}
\end{table}

\noindent\textbf{Datasets.}
Table~\ref{tab:datasets} summarizes all 11 continuous multivariate streams across two tiers, spanning 2,000 to 350,000 time steps and 5 to 66 channels. The core tier pairs synthetic streams isolating univariate shifts in SYNTH1 and correlation breaks in SYNTH2 with rare-event GECCO water telemetry~\cite{moritz2018gecco}. The monitoring tier draws eight complete streams from the official TSB-AD-M Eval split~\cite{liu2024elephant}. It covers all five CATS Eval sequences, CATS~1, 2, 4, 5, and 6 because CATS~3 belongs to the official Tuning split, together with the shortest complete Eval stream without missing values from each remaining high-dimensional source, SMD~8, Exathlon~3, and SWaT~1. Seven streams provide public descriptions of physical channels that activate channel triage, covering GECCO, all five CATS sequences, and Exathlon~3, whereas SYNTH1, SYNTH2, SMD~8, and SWaT~1 use generic channel indices and skip triage automatically.

\noindent\textbf{Baselines.}
We compare against zero-shot LLM and VLM detectors, including text and vision variants of LLM-TSAD~\cite{llmtsad2025} and AnomLLM~\cite{zhou2025can}, which scan channels independently and take the union of per-channel alerts, alongside tool-using TSAgent~\cite{tsagent2025}. For label-free statistical references, we include joint multivariate IF-M and LOF, four per-channel TSB-AD detectors~\cite{liu2024elephant,llmtsad2025} covering PCA, KMeans-U, IF-TSB-U, and MP, and four fixed Boolean fusions combining IF-M, PCA, and the Stage~1 detector bank.

\noindent\textbf{Primary Evaluation Protocol.}
Sections~\ref{sec:exp:main}--\ref{sec:exp:efficiency} run the primary suite on open-weight DeepSeek-V4.1-Flash, referred to as \emph{DeepSeek-Flash}, in text mode at temperature 0.2 under matched 8-worker concurrency across three repetitions. We evaluate \method{}, Stage~1, and all statistical baselines on all 11 streams in Tables~\ref{tab:statistical-summary} and~\ref{tab:snr-empirical}. To keep API cost manageable for per-channel LLM baselines on the longest CATS streams, matched three-run LLM-TSAD-T comparisons in Table~\ref{tab:main} cover the three core benchmarks plus five monitoring streams spanning every domain, CATS~1, CATS~4, SMD~8, Exathlon~3, and SWaT~1. Component ablations in Table~\ref{tab:ablation} run on SYNTH2 and GECCO, and single-pass uncached latency and API cost in Table~\ref{tab:efficiency} cover the six matched real-world streams, GECCO plus the five matched TSB-AD-M streams.

\noindent\textbf{Multimodal and Cross-Backbone Protocol.}
Section~\ref{sec:exp:extension} evaluates text mode \method{}-T and vision mode \method{}-V against multimodal LLM and VLM baselines under GPT-5.2 on the three core benchmarks. It also compares four additional verifiers, GPT-5.2, GPT-4o, GPT-4.1, and DeepSeek-V3.1 run in one pass at temperature 0.2, alongside three-run DeepSeek-Flash. Exact model snapshots, detector rules, and prompt specifications appear in Appendices~\ref{app:detectors}--\ref{app:execution}.

\noindent\textbf{Metrics.}
We report pointwise F1, which pools timestamp-level decisions across $\hat{y}$ and $y$, together with affiliation F1~\cite{huet2022affiliation}, which measures how close predicted intervals are to each ground-truth event and is our primary event-localization metric.

\subsection{Detection Accuracy Across Fault Types}
\label{sec:exp:main}
\begin{table*}[!t]
\centering
\caption{Main detection results under DeepSeek-Flash text verification, reported as pointwise F1 / affiliation F1. Statistical references use one deterministic run; zero-shot LLM methods report three-run means, with sample SD shown for \method{}. Best F1 and AffF1 among zero-shot LLM methods are bolded.}
\label{tab:main}
\small
\setlength{\tabcolsep}{3pt}
\begin{tabular*}{\textwidth}{@{\extracolsep{\fill}}lrrrr|rrr@{}}
\toprule
\multicolumn{5}{l}{\textit{Statistical references}} & \multicolumn{3}{l}{\textit{Zero-shot LLMs, DeepSeek-Flash, $n{=}3$}} \\
Sequence & Stage~1 & IF-M & LOF & PCA & LLM-TSAD-T & \method{} F1 & \method{} AffF1 \\
\midrule
SYNTH1 & 0.361/0.746 & 0.310/0.875 & 0.315/0.733 & 0.204/0.344 & 0.420/0.817 & $\mathbf{0.534}\pm0.008$ & $\mathbf{0.869}\pm0.007$ \\
SYNTH2 & 0.551/0.816 & 0.155/0.714 & 0.464/0.930 & 0.016/0.346 & 0.048/0.664 & $\mathbf{0.674}\pm0.011$ & $\mathbf{0.907}\pm0.006$ \\
GECCO & 0.042/0.716 & 0.184/0.848 & 0.057/0.700 & 0.053/0.783 & 0.028/0.695 & $\mathbf{0.143}\pm0.025$ & $\mathbf{0.837}\pm0.015$ \\
\midrule
CATS 1 & 0.044/0.675 & 0.050/0.673 & 0.038/0.660 & 0.108/0.637 & 0.040/0.670 & $\mathbf{0.067}\pm0.004$ & $\mathbf{0.714}\pm0.017$ \\
CATS 4 & 0.075/0.680 & 0.115/0.706 & 0.078/0.716 & 0.185/0.788 & 0.060/0.669 & $\mathbf{0.200}\pm0.011$ & $\mathbf{0.728}\pm0.008$ \\
SMD 8 & 0.072/0.672 & 0.219/0.828 & 0.104/0.758 & 0.125/0.773 & 0.065/\textbf{0.669} & $\mathbf{0.078}\pm0.004$ & $0.665\pm0.004$ \\
Exathlon 3 & 0.226/0.677 & 0.865/0.968 & 0.031/0.698 & 0.315/0.736 & 0.232/0.683 & $\mathbf{0.371}\pm0.014$ & $\mathbf{0.762}\pm0.023$ \\
SWaT 1 & 0.234/0.716 & 0.191/0.667 & 0.079/0.740 & 0.234/0.716 & 0.237/0.724 & $\mathbf{0.250}\pm0.032$ & $\mathbf{0.735}\pm0.009$ \\
\midrule
\textbf{8-seq mean} & 0.200/0.712 & 0.261/0.785 & 0.146/0.742 & 0.155/0.640 & 0.141/0.699 & \textbf{0.290} & \textbf{0.777} \\
\bottomrule
\end{tabular*}
\end{table*}

\noindent\textbf{Comparison with Zero-Shot LLM Baselines.}
Table~\ref{tab:main} reports three-run DeepSeek-Flash accuracy across the three core benchmarks and five matched monitoring streams. On the core benchmarks, \method{} leads LLM-TSAD-T in both pointwise F1 and affiliation F1 on every dataset. The largest separation arises on SYNTH2, where correlation breaks leave individual channel levels and scales nearly unchanged. Per-channel prompting misses these joint shifts almost completely, whereas \method{}'s multivariate claims and cross-channel summaries recover them directly at 0.674 pointwise F1 and 0.907 affiliation F1. On rare-event GECCO, sliding-window prompting flags wide swaths of normal telemetry, while claim verification suppresses background alerts and reaches 0.837 affiliation F1. Supplying the identical public GECCO channel description to LLM-TSAD-T leaves its scores nearly unchanged at 0.028 pointwise F1 and 0.693 affiliation F1, confirming that \method{}'s gain comes from supplying localized and cross-channel evidence rather than domain text alone.

Under DeepSeek-Flash, AnomLLM-T trails \method{} across all three core benchmarks and fails to parse its output on dozens of windows across every long monitoring stream, so the lower half of Table~\ref{tab:main} focuses on matched comparisons with LLM-TSAD-T, while complete AnomLLM-T and AnomLLM-V results under GPT-5.2 appear in Table~\ref{tab:extension}. On these five long monitoring streams, \method{} beats LLM-TSAD-T on every stream in pointwise F1 and on four of five streams in affiliation F1, remaining nearly tied on SMD~8. Per-channel detectors accumulate false alarms rapidly as channel count grows, because independent single-channel alerts compound when taking their union. Verifying localized multivariate claims before aggregation avoids this blowup, lifting the eight-stream average from 0.141 pointwise F1 and 0.699 affiliation F1 for LLM-TSAD-T to 0.290 and 0.777, with low cross-run variance across all eight sequences and consistent gains over Stage~1 on CATS~2, 5, and 6 as well.

\begin{table}[!t]
\centering
\caption{Aggregate accuracy and consistency across all 11 continuous streams, comparing Stage~1, six label-free statistical baselines, four fixed Boolean fusions, and \method{} under DeepSeek-Flash across three runs. Best and second-best values per column are bold and underlined.}
\label{tab:statistical-summary}
\small
\setlength{\tabcolsep}{3pt}
\begin{tabular*}{\linewidth}{@{\extracolsep{\fill}}lrrrr@{}}
\toprule
Method & Mean F1 & Mean AffF1 & Med. F1 & Min AffF1 \\
\midrule
Stage~1 & 0.178 & 0.704 & 0.080 & 0.654 \\
IF-M & \underline{0.221} & \underline{0.756} & 0.155 & 0.649 \\
LOF & 0.120 & 0.726 & 0.065 & 0.660 \\
PCA & 0.155 & 0.658 & 0.143 & 0.344 \\
KMeans-U & 0.103 & 0.589 & 0.070 & 0.254 \\
IF-TSB-U & 0.125 & 0.675 & 0.079 & 0.444 \\
MP & 0.118 & 0.643 & 0.070 & 0.446 \\
IF $\wedge$ PCA & 0.213 & 0.688 & 0.158 & 0.314 \\
IF $\vee$ PCA & 0.163 & 0.733 & 0.143 & \underline{0.663} \\
IF/PCA/Bank OR & 0.156 & 0.698 & 0.088 & 0.657 \\
IF/PCA/Bank Maj. & 0.189 & 0.748 & \underline{0.167} & 0.651 \\
\method{} & \textbf{0.254} & \textbf{0.759} & \textbf{0.200} & \textbf{0.665} \\
\bottomrule
\end{tabular*}
\end{table}

\noindent\textbf{Comparison with Statistical Baselines and Fusions.}
Table~\ref{tab:main} shows that an individual statistical detector can excel on a favorable stream, such as IF-M on Exathlon~3 or SMD~8, which lifts IF-M slightly above \method{} on the eight-stream mean affiliation F1. Both streams produce dense alerts across 31 to 38 channels where Stage~1 flags nearly the entire timeline, and frequent normal workload bursts look locally unusual inside bounded windows, so Stage~2 keeps high recall but lower precision than IF-M, which scores each timestamp globally across all channels. On a new unlabeled stream, however, operators do not know which anomaly types will appear, making reliability across diverse streams more important than single-stream peaks. Individual label-free baselines fail sharply outside their target fault types. PCA collapses on SYNTH2 and GECCO, IF-M degrades on SYNTH2, and LOF drops on Exathlon~3 and SWaT~1. Fixed zero-cost Boolean fusions smooth some isolated failures, yet still inherit uncalibrated raw thresholds.

Table~\ref{tab:statistical-summary} summarizes performance across all 11 continuous streams using mean accuracy, median pointwise F1 so a single favorable stream cannot skew the average, and minimum affiliation F1 across streams to expose severe failures on specific streams. While IF-M approaches \method{} in mean affiliation F1 at 0.756 versus 0.759, that average is pulled upward by single-stream peaks such as Exathlon~3, whereas IF-M drops to 0.155 pointwise F1 on cross-channel SYNTH2. Across all 11 streams, \method{} raises median pointwise F1 by nearly 30\% over IF-M from 0.155 to 0.200, leads the best statistical fusion at 0.167, and avoids the worst-case collapses seen in KMeans-U, PCA, and AND fusion with a minimum affiliation F1 of 0.665.

Across all 11 streams, \method{} also improves over raw Stage~1 on every stream in pointwise F1 and on 10 of 11 in affiliation F1. Unlike one-dimensional score detectors such as IF-M, it outputs tightened event boundaries, supporting channels, and readable verdicts alongside its binary detections.

\subsection{Ablation, Signal Enrichment, and Verdict Quality}
\label{sec:exp:ablation}
\begin{table}[!t]
\centering
\caption{Stage~2 component ablations under DeepSeek-Flash across three runs, reporting mean $\pm$ SD. Relation ablations remove cross-channel summaries from multivariate claims while leaving univariate inputs and verdicts unchanged; boundary-refinement ablations project accepted verdicts back onto their unrefined Stage~1 intervals.}
\label{tab:ablation}
\small
\setlength{\tabcolsep}{3pt}
\begin{adjustbox}{width=\linewidth}
\begin{tabular}{@{}llrr@{}}
\toprule
Dataset & Configuration & Point F1 & AffF1 \\
\midrule
SYNTH2 & Full \method{} & $0.674\pm0.011$ & $0.907\pm0.006$ \\
SYNTH2 & No cross-channel summaries & $0.237\pm0.011$ & $0.592\pm0.038$ \\
SYNTH2 & Per-claim verification & $0.585\pm0.006$ & $0.845\pm0.005$ \\
SYNTH2 & No boundary refinement & $0.669\pm0.000$ & $0.900\pm0.000$ \\
GECCO & Full \method{} & $0.143\pm0.025$ & $0.837\pm0.015$ \\
GECCO & No cross-channel summaries & $0.095\pm0.000$ & $0.750\pm0.014$ \\
GECCO & Per-claim verification & $0.099\pm0.003$ & $0.831\pm0.007$ \\
GECCO & No boundary refinement & $0.056\pm0.003$ & $0.759\pm0.003$ \\
\bottomrule
\end{tabular}
\end{adjustbox}
\end{table}

\noindent\textbf{Stage~2 Component Ablations.}
Table~\ref{tab:ablation} isolates the three Stage~2 mechanisms under three-run DeepSeek-Flash execution on SYNTH2 and GECCO. Removing cross-channel summaries collapses SYNTH2 detection from 0.907 to 0.592 affiliation F1 and degrades GECCO across both metrics by nearly doubling false-positive timestamps, because without correlation and linear-residual summaries compared against the rest of the stream the verifier sees only local univariate traces. Batching up to four type- and channel-matched claims cuts LLM requests by 37.5\% on SYNTH2 and 61.4\% on GECCO while improving accuracy on both benchmarks. Removing boundary refinement by projecting accepted verdicts back onto their unrefined Stage~1 intervals hurts accuracy sharply on GECCO, where pointwise F1 drops from 0.143 to 0.056 and affiliation F1 from 0.837 to 0.759. Across all 11 continuous streams, dropping boundary refinement lowers pointwise F1 on every stream and affiliation F1 on 9 of 11, pulling the 11-stream mean down from 0.254/0.759 to 0.206/0.729 because coarse statistical windows pad around true event edges.

\begin{table}[!t]
\centering
\caption{Timestamp-level SNR decomposition under DeepSeek-Flash across three runs. Stage~1 rates are fixed; post-proposal and final factors average the three runs.}
\label{tab:snr-empirical}
\small
\setlength{\tabcolsep}{3pt}
\begin{tabular*}{\linewidth}{@{\extracolsep{\fill}}lrrrrr@{}}
\toprule
Sequence & $r$ & $f$ & Stage~1 & Post & Final \\
\midrule
SYNTH1 & 0.853 & 0.314 & 2.72 & 2.21 & 6.00 \\
SYNTH2 & 1.000 & 0.181 & 5.52 & 1.69 & 9.31 \\
GECCO & 0.934 & 0.454 & 2.06 & 3.86 & 7.94 \\
CATS 1 & 0.979 & 0.874 & 1.12 & 1.57 & 1.75 \\
CATS 2 & 0.743 & 0.588 & 1.26 & 1.21 & 1.53 \\
CATS 4 & 0.886 & 0.682 & 1.30 & 3.24 & 4.21 \\
CATS 5 & 0.627 & 0.218 & 2.88 & 1.89 & 5.44 \\
CATS 6 & 1.000 & 0.626 & 1.60 & 1.20 & 1.91 \\
SMD 8 & 1.000 & 0.993 & 1.01 & 1.10 & 1.11 \\
Exathlon 3 & 1.000 & 0.990 & 1.01 & 2.02 & 2.05 \\
SWaT 1 & 1.000 & 1.000 & 1.00 & 1.11 & 1.11 \\
\bottomrule
\end{tabular*}
\end{table}

\noindent\textbf{Signal Enrichment and Proposal Coverage.}
Table~\ref{tab:snr-empirical} evaluates the timestamp-level SNR factorization across all 11 streams. On 10 of 11 streams, Stage~1 satisfies $r>f$ and filters out normal timestamps before LLM verification, yielding the strongest enrichment on SYNTH2, CATS~5, SYNTH1, and GECCO. On dense, high-dimensional streams such as SMD~8, Exathlon~3, and SWaT~1, Stage~1 coverage saturates near $f\approx 1$ and filters out very few normal timestamps. Even in this saturated case, the post-proposal factor exceeds one on \emph{every} stream, confirming that Stage~2 verification, boundary tightening, and aggregation consistently raise output SNR. SWaT~1 further demonstrates that filtering out normal timestamps and reducing LLM calls are separate effects, since even at $r=f=1$, merging co-occurring triggers into a smaller set of typed claims cuts LLM requests by 47.9\% compared with per-channel window scanning.

Examining Stage~1 proposal coverage shows that univariate and multivariate detectors complement each other. Stage~1 achieves full event coverage on SYNTH1 and SYNTH2 and covers 21 of 22 events on GECCO, with padded local contexts overlapping all 22 events. On SYNTH2, univariate detectors miss all four correlation breaks while multivariate detectors cover every event; on GECCO, univariate tests drive near-complete event recall, and channel triage trims merged GECCO claims from 510 to 386 while preserving all 21 Stage~1 hits. Stage~1 parameter sensitivity, including the per-channel excursion cap behind the single missed GECCO event, appears in Appendix~\ref{app:detectors}.

\begin{figure}[!t]
  \centering
  \includegraphics[width=0.85\columnwidth]{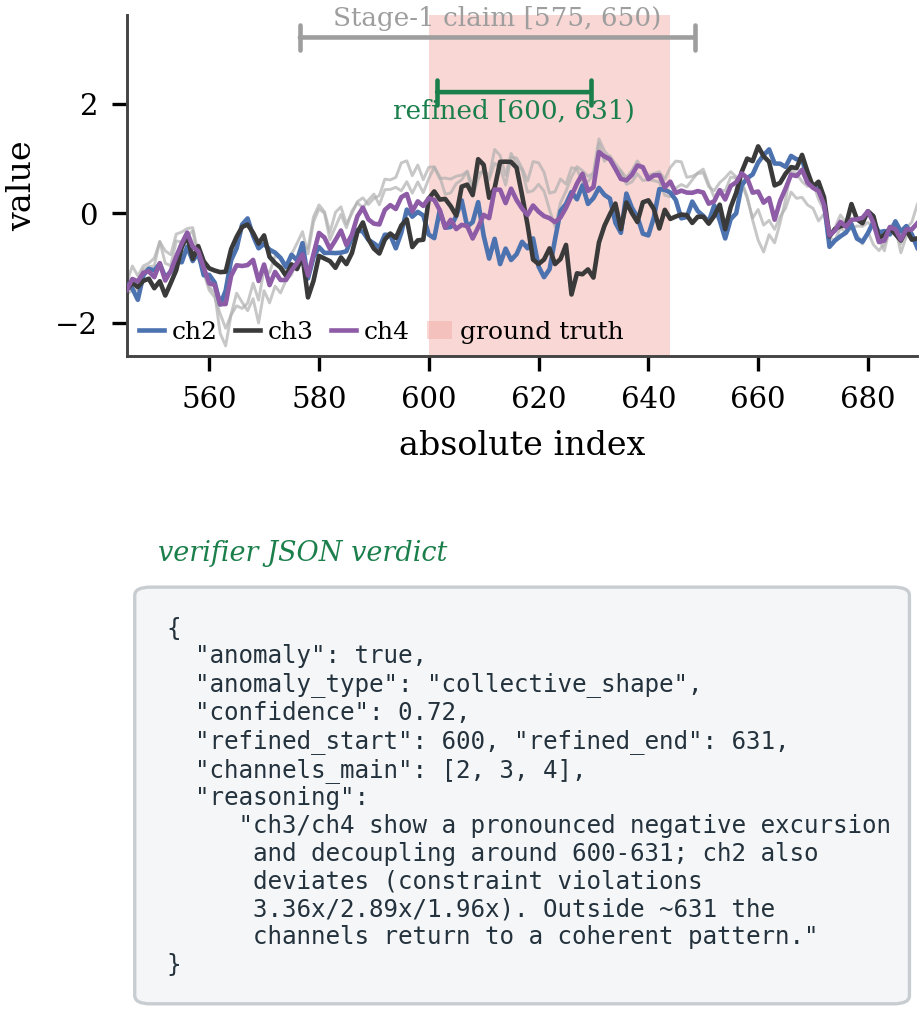}
  \Description{A multivariate claim with a shared refined event interval.}
  \caption{Example accepted SYNTH2 claim verdict in text mode. Stage~2 refines a coarse Stage~1 dimensionality proposal from $[575,650)$ across five channels to $[600,631)$ on supporting channels $\{2,3,4\}$.}
  \label{fig:claim-example}
\end{figure}

\begin{figure}[!t]
  \centering
  \includegraphics[width=0.85\columnwidth]{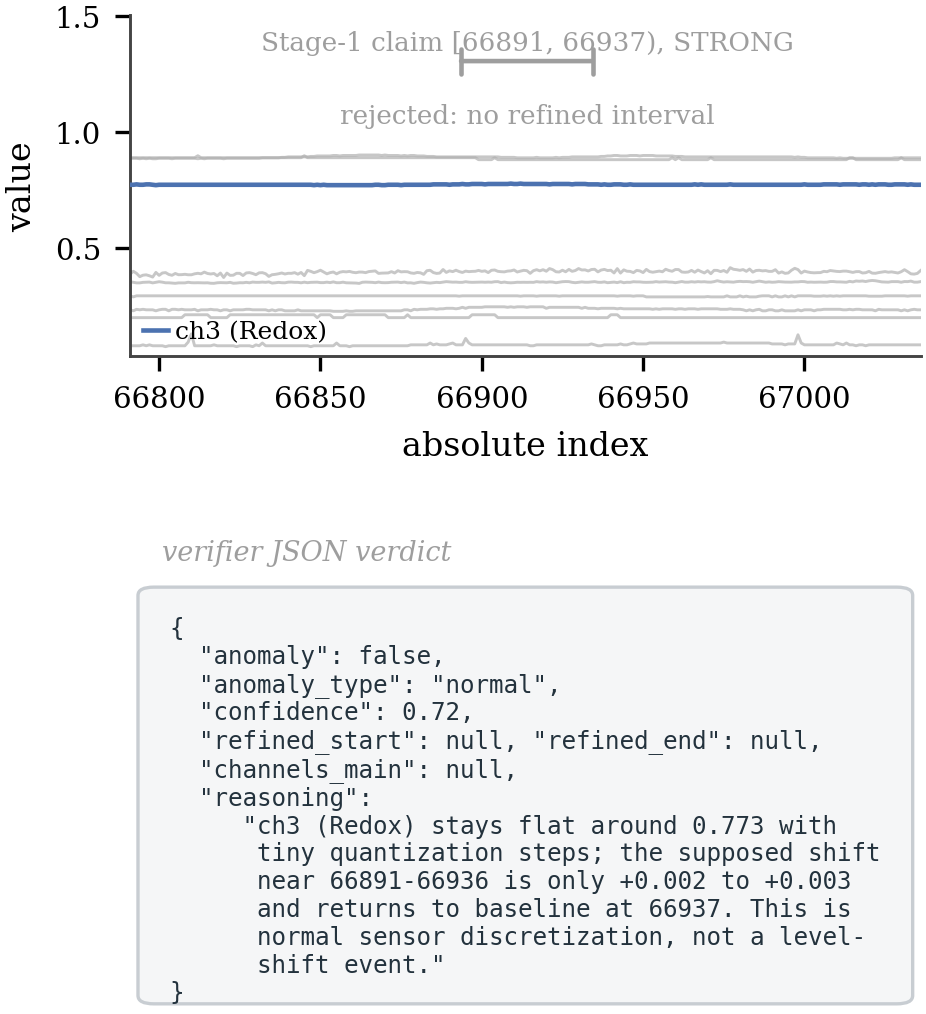}
  \Description{A statistical candidate rejected over a labeled-normal GECCO interval.}
  \caption{Example rejected GECCO claim verdict in text mode. Stage~2 rejects a strong-tier level-shift candidate on Redox caused by a brief sensor quantization step.}
  \label{fig:claim-reject}
\end{figure}

\noindent\textbf{Qualitative Verdicts.}
Figures~\ref{fig:claim-example} and~\ref{fig:claim-reject} illustrate concrete Stage~2 verdicts in text mode. On SYNTH2, Stage~1 proposes a coarse dimensionality anomaly over $[575,650)$ across all five channels; Stage~2 confirms the fault, refines the type label to a descriptive collective-shape tag, isolates $\{2,3,4\}$ as supporting channels, and tightens boundaries to $[600,631)$ aligned with onset. On GECCO, Stage~2 inspects a strong-tier level-shift claim on the Redox channel, identifies a brief $+0.002$ quantization step over a $0.773$ baseline, and rejects the false alarm even though three statistical detectors triggered on that interval.

\noindent\textbf{Channel Attribution and Repeatability.}
Across all 44 documented CATS events under three-run DeepSeek-Flash verification, \method{} sharpens channel-level localization, raising channel-set F1 from 0.241 for raw Stage~1 triggers to 0.409 for \method{} verdicts, with 0.540 union hit@1. Across all 11 continuous streams, the three runs agree on accepting or rejecting the same claim over 93.3\% of the time on every stream.

\subsection{Execution Efficiency Across Workloads}
\label{sec:exp:efficiency}
\begin{table*}[!t]
\centering
\caption{End-to-end 8-worker latency, inference work, and billed API cost on six real monitoring streams under DeepSeek-Flash. Paired columns report \method{} as V and LLM-TSAD-T as B. \method{} Wall includes full Stage~1 CPU execution, channel triage, evidence construction, Stage~2 verification, and aggregation; negative Wall $\Delta$ denotes lower end-to-end latency. LLM-TSAD-T GECCO requests include 10 transient API retries over 315 nominal windows.}
\label{tab:efficiency}
\small
\setlength{\tabcolsep}{3pt}
\begin{tabular*}{\linewidth}{@{\extracolsep{\fill}}lrrrrrrrr@{}}
\toprule
Sequence & $N/D$ & Clm/1k & Req.\ V/B & Tok.\ M V/B & Cost$\downarrow$ & Stg1 s & Wall s V/B & Wall $\Delta$ \\
\midrule
GECCO & 69k/9 & 5.6 & 149/325 & 1.59/5.68 & 72.9\% & 13.8 & 55.1/65.5 & \textbf{-15.8\%} \\
CATS 1 & 100k/17 & 3.5 & 116/850 & 1.63/14.69 & 88.7\% & 25.2 & 64.2/132.4 & \textbf{-51.5\%} \\
CATS 4 & 195k/17 & 2.0 & 144/1666 & 1.52/28.80 & 94.7\% & 41.3 & 95.5/260.6 & \textbf{-63.3\%} \\
SMD 8 & 21k/38 & 25.7 & 327/423 & 4.14/7.33 & 32.2\% & 33.2 & 113.6/71.0 & +60.0\% \\
SWaT 1 & 15k/66 & 30.7 & 275/528 & 2.50/9.09 & 50.7\% & 55.0 & 135.3/70.4 & +92.2\% \\
Exathlon 3 & 43k/31 & 12.0 & 224/696 & 2.91/12.11 & 74.9\% & 36.4 & 106.4/134.1 & \textbf{-20.6\%} \\
\bottomrule
\end{tabular*}
\end{table*}

\noindent\textbf{Complexity.}
In Stage~1, univariate scanning runs in $O(DN\log N)$ time for FFT frequency tests, $O(DNw_t)$ for flat-trend smoothing with $w_t=\max(\lfloor 0.04N\rfloor,\allowbreak 30)$, and $O(DN)$ for the remaining point and windowed tests. PCA residual scanning takes $O(ND\min(N,D))$ time and pairwise windowed correlation takes $O(D^2N)$ time, so pairwise correlation scanning runs only up to $D\leq 50$. For Stage~2, per-channel LLM baselines issue $D\lceil N/s\rceil$ nominal window calls, equal to 630 calls for AnomLLM and 315 calls for LLM-TSAD on GECCO, whereas \method{} issues at most one channel-triage call plus $O(|\mathcal{C}|)$ batched claim calls.

\noindent\textbf{Matched 8-Worker Latency and Cost.}
Table~\ref{tab:efficiency} compares end-to-end 8-worker execution across the six matched real-world streams. Replacing per-channel window scanning with batched claim verification lowers API requests, total tokens, and billed cost on every stream, reducing total billed API cost across all six streams by 80.2\%.

End-to-end wall-clock latency falls into two runtime cases governed by stream length and candidate density per 1,000 timestamps. On long streams with sparse-to-moderate candidate density, including GECCO, CATS~1, CATS~4, and Exathlon~3, saved LLM inference time outweighs full Stage~1 CPU execution, cutting wall-clock latency by up to 63.3\% on CATS~4 from 260.6\,s to 95.5\,s. Conversely, on shorter high-dimensional streams with dense triggers such as SMD~8 and SWaT~1, running all Stage~1 detectors on CPU and generating structured verdicts takes longer than the time saved from fewer API calls, even though requests, tokens, and API cost remain substantially lower. Very short synthetic streams of length $N=2{,}000$ exhibit the same tradeoff because sliding-window baselines finish in five single-window calls.

\subsection{Multimodal Vision and Cross-Backbone Generalization}
\label{sec:exp:extension}
\begin{table}[!t]
\centering
\caption{Closed-model and multimodal vision evaluation under GPT-5.2 on the core benchmarks, reported as pointwise F1 / affiliation F1. \method{}-T and \method{}-V denote text and vision modes with default claim batching; best F1 and AffF1 per benchmark are bolded.}
\label{tab:extension}
\small
\setlength{\tabcolsep}{3pt}
\begin{tabular*}{\linewidth}{@{\extracolsep{\fill}}lccc@{}}
\toprule
Method & SYNTH1 & SYNTH2 & GECCO \\
\midrule
AnomLLM-T & 0.241/0.656 & 0.209/0.698 & 0.027/0.715 \\
AnomLLM-V & 0.187/0.638 & 0.170/0.651 & \textbf{0.198}/0.611 \\
LLM-TSAD-T & 0.283/0.759 & 0.164/0.653 & 0.024/0.668 \\
LLM-TSAD-V & 0.484/0.875 & 0.042/0.656 & 0.036/0.722 \\
TSAgent & 0.249/0.658 & 0.000/0.347 & 0.181/0.470 \\
\method{}-T & 0.506/\textbf{0.913} & 0.565/0.905 & 0.108/0.802 \\
\method{}-V & \textbf{0.560}/0.906 & \textbf{0.742}/\textbf{0.943} & 0.114/\textbf{0.837} \\
\bottomrule
\end{tabular*}
\end{table}

\begin{table}[!t]
\centering
\caption{Verifier-backbone sensitivity on the core benchmarks, reported as pointwise F1 / affiliation F1 for text mode T and vision mode V under default claim batching. DeepSeek-Flash reports three-run means; dashes mark text-only models.}
\label{tab:backbone}
\small
\setlength{\tabcolsep}{3pt}
\begin{adjustbox}{width=\linewidth}
\begin{tabular}{@{}lcccccc@{}}
\toprule
Backbone & SYN1-T & SYN1-V & SYN2-T & SYN2-V & GECCO-T & GECCO-V \\
\midrule
DeepSeek-Flash & 0.534/0.869 & -- & 0.674/0.907 & -- & 0.143/0.837 & -- \\
GPT-5.2 & 0.506/0.913 & 0.560/0.906 & 0.565/0.905 & 0.742/0.943 & 0.108/0.802 & 0.114/0.837 \\
GPT-4o & 0.485/0.899 & 0.416/0.850 & 0.719/0.931 & 0.733/0.934 & 0.086/0.773 & 0.073/0.768 \\
GPT-4.1 & 0.498/0.910 & 0.472/0.897 & 0.756/0.939 & 0.704/0.930 & 0.101/0.764 & 0.103/0.777 \\
DeepSeek-V3.1 & 0.450/0.846 & -- & 0.668/0.908 & -- & 0.098/0.799 & -- \\
\bottomrule
\end{tabular}
\end{adjustbox}
\end{table}

\begin{figure*}[!t]
  \centering
  \includegraphics[width=.80\textwidth]{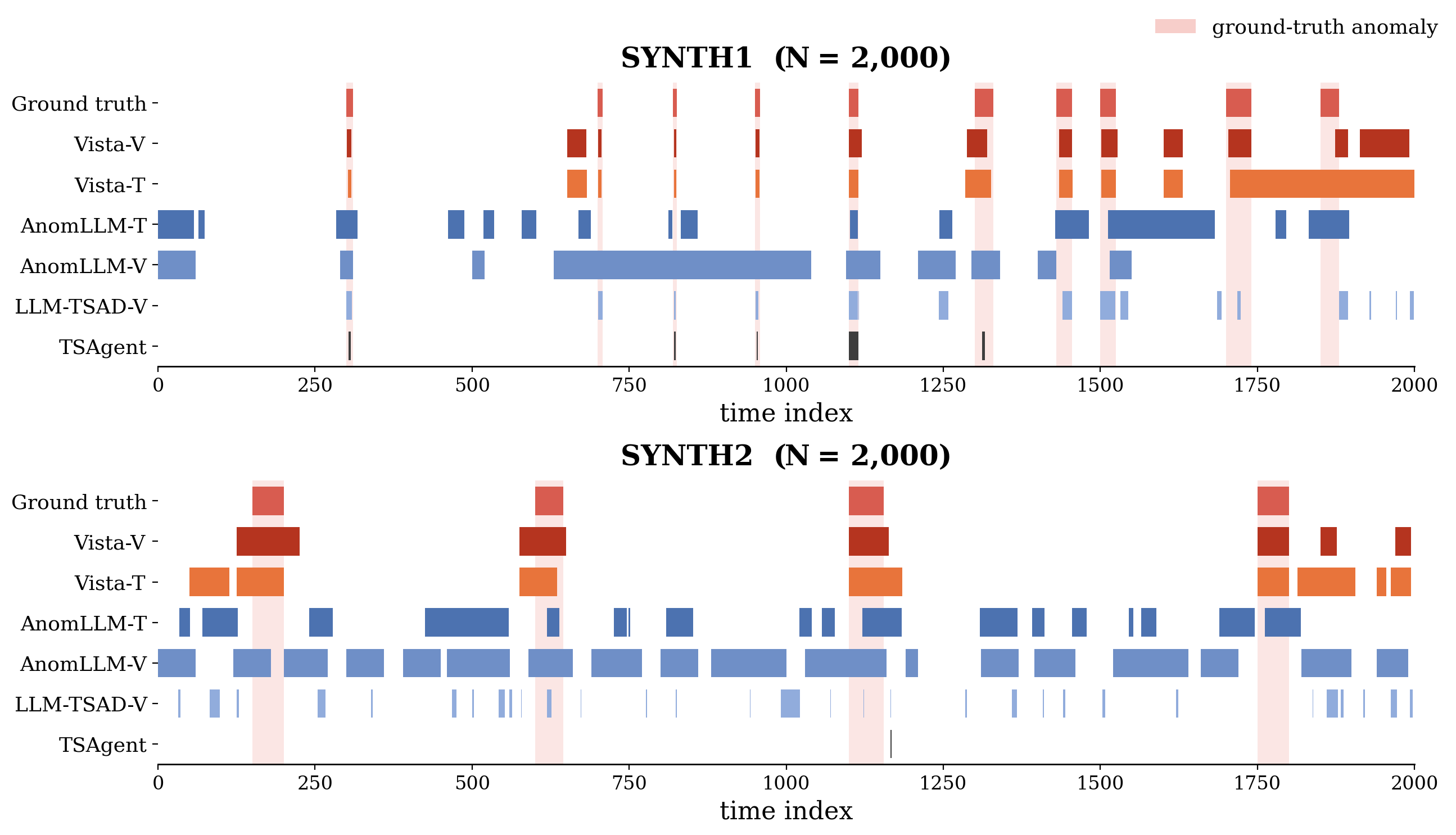}
  \Description{Ground-truth events and method predictions on the synthetic sequences.}
  \caption{Predictions on SYNTH1 and SYNTH2 under GPT-5.2, comparing representative text and vision baselines with \method{}. Red bands mark ground truth.}
  \label{fig:baselines-viz}
\end{figure*}

Table~\ref{tab:extension} evaluates text mode \method{}-T and vision mode \method{}-V against zero-shot LLM and VLM baselines under GPT-5.2 on the three core benchmarks. Both \method{} variants outperform all LLM and VLM baselines in affiliation F1 across SYNTH1, SYNTH2, and GECCO, as visualized in Figure~\ref{fig:baselines-viz}. Adding rendered local plots in \method{}-V lifts correlation-break detection on SYNTH2 from 0.565/0.905 to 0.742 pointwise F1 and 0.943 affiliation F1. On GECCO, AnomLLM-V at 0.198 and TSAgent at 0.181 reach higher pointwise F1 than \method{}-V at 0.114 because they trigger sparsely on a subset of longer anomalies, achieving timestamp recalls of only 0.385 and 0.181; missing most shorter events leaves their event-level affiliation F1 at 0.611 and 0.470, far below \method{}-V at 0.837.

Table~\ref{tab:backbone} compares five verifier backbones across open-weight and closed models, linking our primary DeepSeek-Flash results to GPT-5.2, GPT-4o, GPT-4.1, and DeepSeek-V3.1, with exact model snapshots listed in Appendix~\ref{app:execution}. Event localization remains strong across all five backbones on both SYNTH1 and SYNTH2, with modest variation on rare-event GECCO. In text mode, open-weight DeepSeek-Flash surpasses GPT-5.2 in pointwise F1 across all three core benchmarks and matches GPT-5.2 vision affiliation F1 on GECCO, while GPT-5.2 text mode leads on SYNTH1 affiliation F1. On SYNTH2, GPT-5.2 text mode keeps high event localization at 0.905 affiliation F1 with tighter pointwise boundaries at 0.565 F1, while switching to visual context in \method{}-V reaches the highest accuracy across all tested configurations.

\section{Discussion}
\label{sec:discussion}

\noindent\textbf{Limitations.}
Because Stage~2 only inspects proposed regions, recall is bounded by Stage~1 coverage. On shorter high-dimensional streams with dense normal fluctuations, Stage~1 also flags nearly the entire stream, increasing CPU and verification runtime while lowering precision when normal bursts look unusual inside short windows.

\noindent\textbf{Production Extensions.}
These limitations point to three practical extensions for deployment. Replacing full-stream reference statistics with sliding reference windows would support online streaming under non-stationary drift. Adaptively capping low-priority triggers could meet strict latency limits on noisy high-dimensional streams. Finally, logging accepted and rejected claim verdicts creates structured training data for distilling smaller, domain-specific verifiers.

\section{Related Work}
\label{sec:related}

\subsection{Statistical and Deep Anomaly Detection}
\label{sec:related:traditional}
Classical label-free detectors identify unusual observations through local density or isolation~\cite{breunig2000lof,liu2008isolation}, while subsequence methods search for discordant temporal patterns~\cite{yeh2016matrixprofile,nakamura2020merlin}; TSB-UAD and TSB-AD standardize evaluation across heterogeneous benchmarks~\cite{paparrizos2022tsbuad,liu2024elephant}. Deep multivariate detectors model temporal dynamics and inter-channel dependencies via recurrent latent models, reconstruction objectives, Transformers, or graph and state-space architectures~\cite{su2019omnianomaly,audibert2020usad,li2021interfusion,tuli2022tranad,xu2022anomalytransformer,feng2021nsibf,han2022fusagnet,yang2023dcdetector}, and production monitors pair scalable statistical scores with operational pipelines~\cite{ren2019sr}. While effective when target data are plentiful, learned models require target-domain training or threshold calibration outside our strict zero-shot setting.

Both classical and learned detectors mainly emit point or window scores. Without target labels, score thresholds cannot be calibrated reliably against false alarms, multiple detectors emit overlapping responses around a single physical event, and supporting channels remain implicit, motivating event-level verdicts and event-aware evaluation~\cite{huet2022affiliation}.

\subsection{LLM-Based Detection and Verification}
\label{sec:related:llm}
Recent LLM-based TSAD methods mainly explore serialization, visual rendering, or hybrid pipelines. SigLLM serializes observations for direct prompting and forecasting-based detection~\cite{alnegheimish2024sigllm}, and AnomLLM pairs text serialization with rendered plots~\cite{zhou2025can}. LLMAD retrieves positive and negative reference segments from a labeled target library~\cite{liu2024llmad}, which is unavailable at deployment without target labels. Among hybrid designs, LEAD pre-filters raw streams before LLM inspection~\cite{lead2025}; LLM-TSAD applies statistical decomposition with explicit indices and domain-context filtering on individual channels~\cite{llmtsad2025}; TSAgent equips an LLM with analytical tools for interactive natural-language queries~\cite{tsagent2025}; and TSAD-Agents uses a checking agent to reflect over detector outputs across multiple agent turns~\cite{xu2026can}. In contrast, \method{} bridges full-stream multivariate screening and batched single-pass verification through typed claims paired with cross-channel summaries.

Time series foundation models and multimodal alignment studies focus on general forecasting, representation learning, or conversational analysis~\cite{gruver2023large,jin2024timellm,goswami2024moment,ansari2024chronos,wu2023timesnet,xie2025chatts}. Separately, verifier models and LLM judges decouple generation from evaluation in math and text tasks~\cite{cobbe2021verifiers,lightman2024verify,kim2024prometheus2,zheng2023judging}, where candidates are discrete outputs with fixed boundaries. Extending verification to continuous multivariate telemetry additionally requires proposing localized candidate events, computing cross-channel summaries, and projecting refined verdicts back onto pointwise streams.

\section{Conclusion}
\label{sec:conclusion}
We presented \method{}, a training-free detect-then-verify framework for zero-shot multivariate time series anomaly detection that connects statistical candidate screening with local LLM verification through structured anomaly claims. Our diagnostic SNR factorization separates Stage~1 background filtering from Stage~2 verification gain, and experiments across 11 synthetic and real monitoring streams show that \method{} avoids the severe failures of individual statistical detectors on mismatched fault types while achieving stronger accuracy, lower API cost, and lower end-to-end latency on long streams than per-channel zero-shot LLM baselines. Evaluation across five open-weight and closed verifiers shows that \method{} does not rely on a single model and keeps its accuracy and cost advantages under matched backbones as models advance. Even as base models gain stronger native time-series capabilities, separating high-recall statistical screening from local verification grounded in cross-channel summaries remains an effective way to localize multivariate faults at low inference cost.

\appendix

\section{Stage~1 Detector Settings}
\label{app:detectors}
Table~\ref{tab:detectors} lists the fixed settings of all nine Stage~1 detectors. Windowed tests scale from $w=\min(500,\allowbreak\max(50,\allowbreak\lfloor N/150\rfloor))$ with branch-specific strides, while point, rolling-median, and trend tests use local scales. Per-channel triggers are capped at 50 intervals, and pairwise correlation runs for $2\leq D\leq 50$. On GECCO, raising that cap to 100 recovers the single missed Stage~1 event for 22/22 coverage at 33.5\% more merged claims. Sweeping the PCA cutoff over 4.0, 5.0, and 6.0 keeps coverage unchanged at 10/10 on SYNTH1, 4/4 on SYNTH2, and 21/22 on GECCO. Halving or doubling $w$ without reclipping keeps recall stable, with doubling trimming merged claims from 33 to 20, 16 to 9, and 510 to 482 while missing one short SYNTH2 event.

\begin{table}[!t]
\centering
\caption{Fixed Stage~1 detector settings shared across all datasets, with univariate tests above the rule and multivariate tests below.}
\label{tab:detectors}
\footnotesize
\setlength{\tabcolsep}{3pt}
\begin{adjustbox}{max width=\columnwidth}
\begin{tabular}{@{}l l l@{}}
\toprule
Detector & Statistic & Fixed setting \\
\midrule
Spike & global $z$ + local prominence & $z_{\mathrm{global}}\ge 3.5$ \\
Spike-residual & STL residual MAD-$z$ & $z\ge 4.0$ \\
Level shift & rolling-median MAD-$z$ & $z\ge 3.0$ \\
Variance burst & window/context std ratio & ratio $\ge 4.5$ \\
Change point & first-diff MAD-$z$ + stability & MAD-$z\ge 6.0$, $z_{\text{shift}}\ge 0.6$ \\
Flat trend & smoothed-slope MAD-$z$ & $w_t=\max(\lfloor 0.04N\rfloor,30)$, $z\ge 4.0$ \\
Frequency & dominant-period shift & peak ratios $>10,\geq3$; $|\log_2(p/p_0)|>0.6$ \\
\midrule
Correlation break & windowed Pearson $\Delta r$ & $|\Delta r_{ij}|>1.0$ \\
Dimensionality & PCA residual MAD-$z$ & $k=\max(1,\lfloor0.5D\rfloor)$, $z>5.0$ \\
\bottomrule
\end{tabular}
\end{adjustbox}
\end{table}

\section{Aggregation Settings}
\label{app:aggregation}
\noindent\textbf{Claim construction.}
Stage~1 triggers are bucketed by anomaly type and exact channel set, merging nearby intervals within each bucket whenever their gap is at most $g=\max\{5,\min(\lfloor0.2L\rfloor,50)\}$ for longer interval length $L$. Each claim retains peak severity and its voting tier across overlapping detector types, assigning \texttt{strong} when at least two types overlap.

\noindent\textbf{Context and batching.}
Each claim of length $\ell$ pads both sides by $\max(100,\ell)$ samples clipped to $[0,N)$. Buckets with at least three claims split into batches of up to four, while smaller buckets and failed batches run per-claim verification.

\noindent\textbf{Score aggregation.}
Accepted claims update $\mathbf{s}[j]\leftarrow\max(\mathbf{s}[j],\gamma_c)$ over $j\in\widetilde{I}_c$, while rejected claims leave $\mathbf{s}\in[0,1]^N$ unchanged. A width-5 uniform filter smooths points whose neighborhood exceeds 30\% positive fraction, yielding $\hat{y}[j]=\mathbf{1}[\mathbf{s}[j]\geq0.4]$.

\section{Execution Rules and Prompts}
\label{app:execution}
\noindent\textbf{Model Snapshots and Runtime Handling.}
Primary runs use DeepSeek-V4.1-Flash via \texttt{deepseek-\allowbreak flash} in non-thinking mode; multimodal and backbone runs use \texttt{gpt-5.2-\allowbreak20251211}, \texttt{gpt-4o-\allowbreak20241120}, \texttt{gpt-4.1-\allowbreak20250414}, and \texttt{DeepSeek-V3.1}. Stage~2 runs at temperature 0.2 with up to three retries and a circuit breaker. JSON parsing strips code fences and falls back to brace extraction; empty single-claim parses default to rejection, mismatched batches fall back to per-claim verification, and invalid bounds clip to the padded window.

\noindent\textbf{Prompt Specifications and Output Schemas.}
User prompts supply dataset descriptions, voting tier, candidate channels, cross-channel correlation and linear-residual summaries for multivariate claims, absolute-indexed samples at stride $\max(1,\allowbreak\lfloor L/250\rfloor)$ over padded length $L$ for up to five candidate channels, and a plot in vision mode. The three fixed system prompts operate as follows:

\noindent\rule{\linewidth}{0.4pt}

\noindent{\footnotesize\sloppy
\textbf{1. Single-Claim Verification.} Instructs the model to act as a precise time-series anomaly verifier given the candidate type, channels, tentative interval, padded window, voting tier, indexed observations, cross-channel summaries, and optional plot. A \texttt{strong} tier from at least two detector types acts as a confirmation prior unless contradicted by data, whereas a \texttt{weak} tier defaults to rejection unless deviations exceed $2\sigma$ or show clear shape shifts. For correlation-break and dimensionality claims, the verifier checks joint patterns such as correlation flips, drift, phase shifts, or shape breaks without requiring large univariate amplitude changes, discounts solo confounders, and lists decisive channels in \texttt{channels\_main}. Output JSON: \texttt{anomaly} bool, \texttt{confidence} float, \texttt{anomaly\_type} str, \texttt{refined\_start}/\texttt{refined\_end} int or null, \texttt{channels\_main} int list or null, \texttt{evidence\_indices} int list, and \texttt{reasoning} in 1--3 sentences.

\noindent\textbf{2. Batch Extension.} Evaluates up to four type- and channel-matched claims independently under the same rules and returns a JSON \texttt{verdicts} array keyed by \texttt{claim\_id}, setting refined bounds to null when \texttt{anomaly} is false.

\noindent\textbf{3. Channel Triage.} Given dataset descriptions and $D$, partitions channels into \texttt{core\_channels} and \texttt{confounder\_channels} with \texttt{has\_semantics} bool and \texttt{reasoning} str, returning empty lists with \texttt{has\_semantics} false for generic channel indices.\par}

\noindent\rule{\linewidth}{0.4pt}

\bibliographystyle{ACM-Reference-Format}
\bibliography{refs}

\end{document}